\documentclass[conference]{IEEEtran}
\IEEEoverridecommandlockouts
\usepackage{cite}
\usepackage{amsmath,amssymb,amsfonts}
\usepackage{algorithmic}
\usepackage{graphicx}
\usepackage{textcomp}
\usepackage{xcolor}

\usepackage{mathrsfs}
\usepackage{mathptmx}
\DeclareMathAlphabet{\mathpzc}{OT1}{pzc}{m}{it}
\usepackage[T1]{fontenc}
\usepackage{array,tabularx}
\usepackage{adjustbox}
\usepackage[hidelinks]{hyperref}

\def\BibTeX{{\rm B\kern-.05em{\sc i\kern-.025em b}\kern-.08em
    T\kern-.1667em\lower.7ex\hbox{E}\kern-.125emX}}
\begin{document}

\title{Motor Imagery EEG Signal Classification Using Machine Learning for Brain–Computer Interfaces: A Comparative Analysis}

\author{\IEEEauthorblockN{Subrato Bharati}
\IEEEauthorblockA{\textit{Department of Electrical and Computer Engineering} \\
\textit{Concordia University}\\
Montreal, QC, Canada \\
Email: subratobharati1@gmail.com}

}

\maketitle

\begin{abstract}
This paper focuses on the classification of motor imagery for EEG-based brain–computer interface (BCI) applications using machine learning. This technology will assist patients with motor disabilities, support rehabilitation and diagnosis, and open the path to future human-computer interactions. This paper presents a comprehensive comparative analysis of six different models with the combination of deep learning and traditional machine learning models within a unified processing framework, covering CNN, LSTM, EEGNet, hybrid CNN-LSTM, Random Forest, and SVM models. Extensive experiments on motor-imagery EEG data demonstrate that the hybrid CNN-LSTM achieves superior performance, outperforming all other models in terms of all evaluation metrics. A detailed quantitative and qualitative analysis is performed based on confusion matrices, class-wise error rates, misclassification trends, calibration curves, feature-importance analysis, and model interpretability, providing a robust understanding of model behavior and reliability. This paper also demonstrates a rigorous evaluation pipeline and interpretability-driven insights. Finally, we deploy a FastAPI pipeline to observe reproducibility and compare the testing results of the API with those obtained without the API for all six models used.
\end{abstract}


\section{Introduction}
Electroencephalography (EEG)-based brain-computer interfaces (BCIs) provide a direct communication pathway between the human brain and external devices by translating neural activity into machine-interpretable commands \cite{b1}. Motor imagery-based EEG classification has achieved significant attention due to its non-invasive nature and its potential for restoring mobility and communication in individuals with motor impairments \cite{b2}. However, EEG signals are inherently noisy, non-stationary, and characterized by low signal-to-noise ratios, which make robust feature extraction and classification highly challenging \cite{b3}.

\subsection{Problem Statement}
The goal is to develop machine learning models that can automatically classify electroencephalography (EEG) signals into classifications of motor imagery (MI) based on brain activity patterns \cite{b4}.

Let an EEG training dataset $D_{\text{train}} = \{ (X^{(i)}, y^{(i)}) \}_{i=1}^N$ wherein $X^{(i)} \in \mathbb{R}^d$ represents a feature vector extracted from preprocessed EEG signals and $y^{(i)} \in \{0, 1, 2, 3\}$ denotes the corresponding motor imagery class label. We can minimize the loss by 
\begin{equation}
\min_{\theta} \; \frac{1}{N} \sum_{i=1}^N \mathcal{L}\!\big(y^{(i)}, f(X^{(i)};\theta)\big) + \lambda \, \Omega(\theta)
\end{equation}
where $\mathcal{L}$ is the loss function and $\Omega(\theta)$ represents regularization terms.

Our goal is to solve the ML problem that is a supervised and multi-class classification problem. Formally, the aim is to learn a model $\mathpzc{f}$ from an input $X$ (the preprocessed EEG data) to a discrete output $y$ (the MI class label). The function is learned from a labeled dataset $D$ consisting of many input-output pairs $(X^{(i)}, y^{(i)})$. This process must find the parameters of the model $\mathpzc{f}$ that minimize the difference between the predicted labels and the true labels across the training dataset.

The input to the ML model is a preprocessed representation of a single trial of multiple channel EEG. A data matrix of EEG represents electrical voltage over time from multiple electrodes or channels placed on the scalp. Typically, the EEG data has epoch, meaning it is segmented into time windows corresponding to specific MI events. The raw data is not directly suitable for training a model, and must be cleaned and transformed. We will use some common preprocessing steps, include artifact removal, band-pass filtering, dimensionality reduction, feature representation, etc., for preprocessing the data. Our ML scheme will produce a single, primary output. A categorical label indicating the type of motor imagery the system has identified from the input EEG signals. The output is one of four classes, “Left Hand, Right Hand, Tongue, Feet”.

\subsection{Justification}
BCIs translate brain activity into commands for external devices which offer new applications in assistive technology and neurorehabilitation. A fundamental task in BCIs is recognizing when a user imagines a movement; such a movement could be moving their left hand or right feet \cite{b5,b15}. The most common non-invasive method for recording this brain activity is called EEG. However, manually interpreting EEG signals for MI tasks is infeasible in real-time and requires a lot of expert knowledge, since the signals are complex, noisy, and significantly exhibit variation between individuals. Therefore, an automated system is essential. A machine learning (ML) model that can reliably classify these signals would form the core of a practical BCI, enabling users to control software or hardware through thought alone. The main challenge in MI classification from EEG stems from several inherent characteristics of EEG signals, including low signal-to-noise ratio, nature of high-dimensionality, inter-subject variability, non-stationarity and many more. Traditional machine learning approaches often struggle with these challenges, while advanced machine learning approaches offer promising alternatives but require the development as well as the fine-tuning of these advanced ML models for overcoming the challenges of EEG. The output of a model will typically a probability distribution over all possible classes, and the class with the highest probability is selected as the final prediction. We will evaluate performance of a model on a test set that was not used during training. The primary goal is to achieve the highest performance for the classification. The model should perform well on data from subjects that were not part of the training set, demonstrating it has learned general patterns of MI. We will also show the interpretability for better understanding.

\subsection{Motivation}
Recent research has demonstrated significant progress in MI-EEG classification using various ML approaches. Conventional methods for MI classification depend on manually designed features, which involves extensive preprocessing, feature selection, and the use of a classification algorithm. The authors of \cite{b6} provided a technique to solve the MI classification. However, such technique needs to intricate preprocessing and detailed feature engineering. Other authors of \cite{b7} utilized transformer-based approach to capture both spatial and temporal features for the MI classification. The work of \cite{b8} developed a hybrid optimization technique in neural network to address the challenges of MI classification.

\subsection{Objective and ML Scheme}
While numerous ML approaches exist to MI classification, there is a lack of comprehensive comparative studies that evaluate both traditional and advanced ML methods on the MI classification dataset. This paper aims to fill this gap by comparing six distinct machine learning approaches. For the implementation purpose, we will use BCI Competition IV Dataset 2a \cite{b1} that has 9 subjects performing 4-class motor imagery tasks and 22 EEG channels sampled at 250 Hz of 288 trials per subject.

\subsection{Contribution}
This work presents a comprehensive experiment, evaluation into multi-class EEG motor-imagery classification for BCI applications by systematically comparing classical machine-learning models with modern deep-learning models under a unified preprocessing and evaluation pipeline. Extensive experimentation demonstrates that this hybrid CNN-LSTM model consistently outperforms CNN, LSTM, EEGNet, Random Forest, and SVM classifiers in terms of performance metrics. Additionally, we contribute a detailed quantitative and qualitative analyses, including confusion matrices, class-wise error statistics, feature-importance evaluation, interpretability, calibration assessment, and case-study investigations to provide a deeper understanding of model behavior and reliability. We also provide hyperparameter tuning to understand a model better as well as it can show an ablation study of a best performed model. We deploy FastAPI deployment pipeline to observe the reproducibility, and we compare the testing results of API and without API for all used six models.

\section{Description of the Dataset}
\begin{figure}[!t]
\centering
\includegraphics[width=\columnwidth]{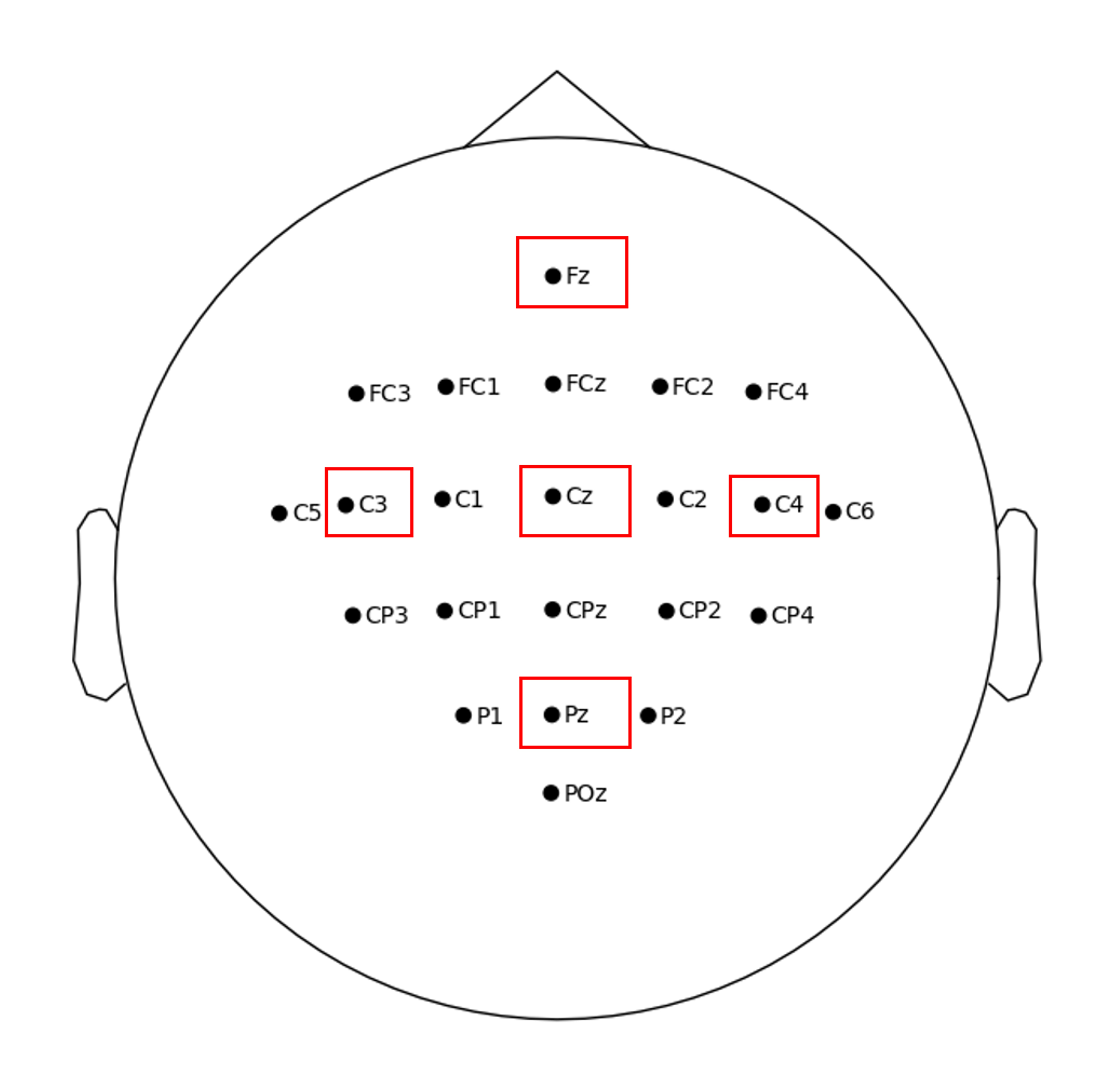}
\caption{Electrode Montage of 22 EEG Channels.}
\label{fig1}
\end{figure}

The BCI Competition IV Dataset 2a, collected from the Institute for Knowledge Discovery, Graz University of Technology, Austria \cite{b4}. This BCI dataset contains EEG data with nine subjects that perform four-class motor imagery (MI) tasks, left hand, right hand, both feet, and tongue movements. Each subject participated in two different sessions on different days, and each session consists of six runs with 48 trials (12 per class). The total number of trials per session is 288. The EEG signals were recorded using 22 Ag/AgCl electrodes arranged according to the 10–20 system that shown in Fig. \ref{fig1}. The sampling rate was 250 Hz, with a band-pass filter between 0.5 Hz and 100 Hz, and a 50 Hz notch filter to suppress line noise. In addition, three monopolar EOG channels were recorded for artifact detection, which result in 25 total channels, 22 EEG and 3 EOG. Each trial began with a fixation cross (t = 0 s), followed by an auditory cue at 2 s, and a visual directional arrow indicating the imagery task, which lasted 1.25 sec. Subjects were asked to continue the imagined movement until the fixation cross disappeared at 6 sec.

\begin{figure}[!t]
\centering
\includegraphics[width=\columnwidth]{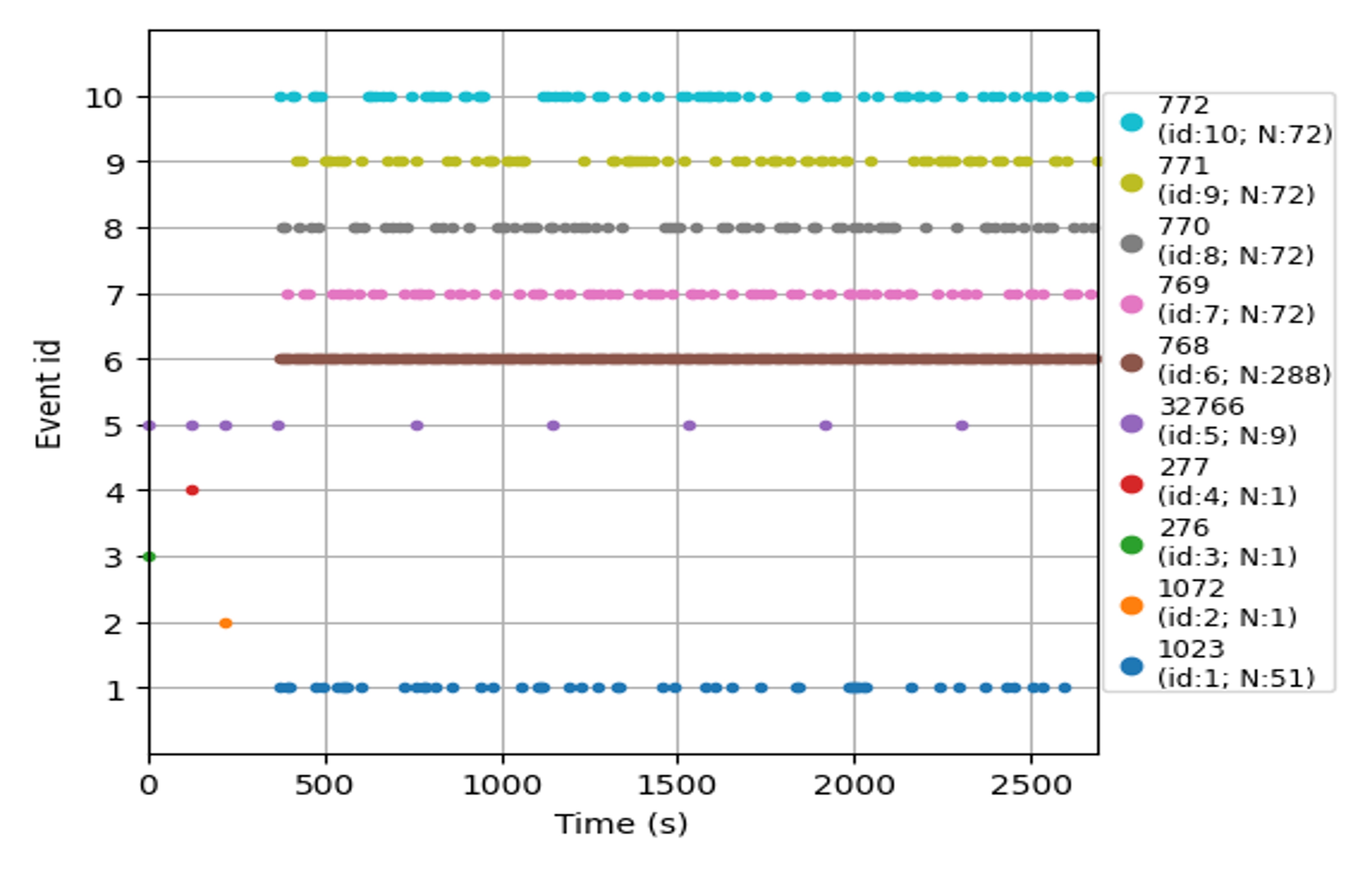}
\caption{Event distribution over time.}
\label{fig2}
\end{figure}

\begin{figure}[!t]
\centering
\includegraphics[width=\columnwidth]{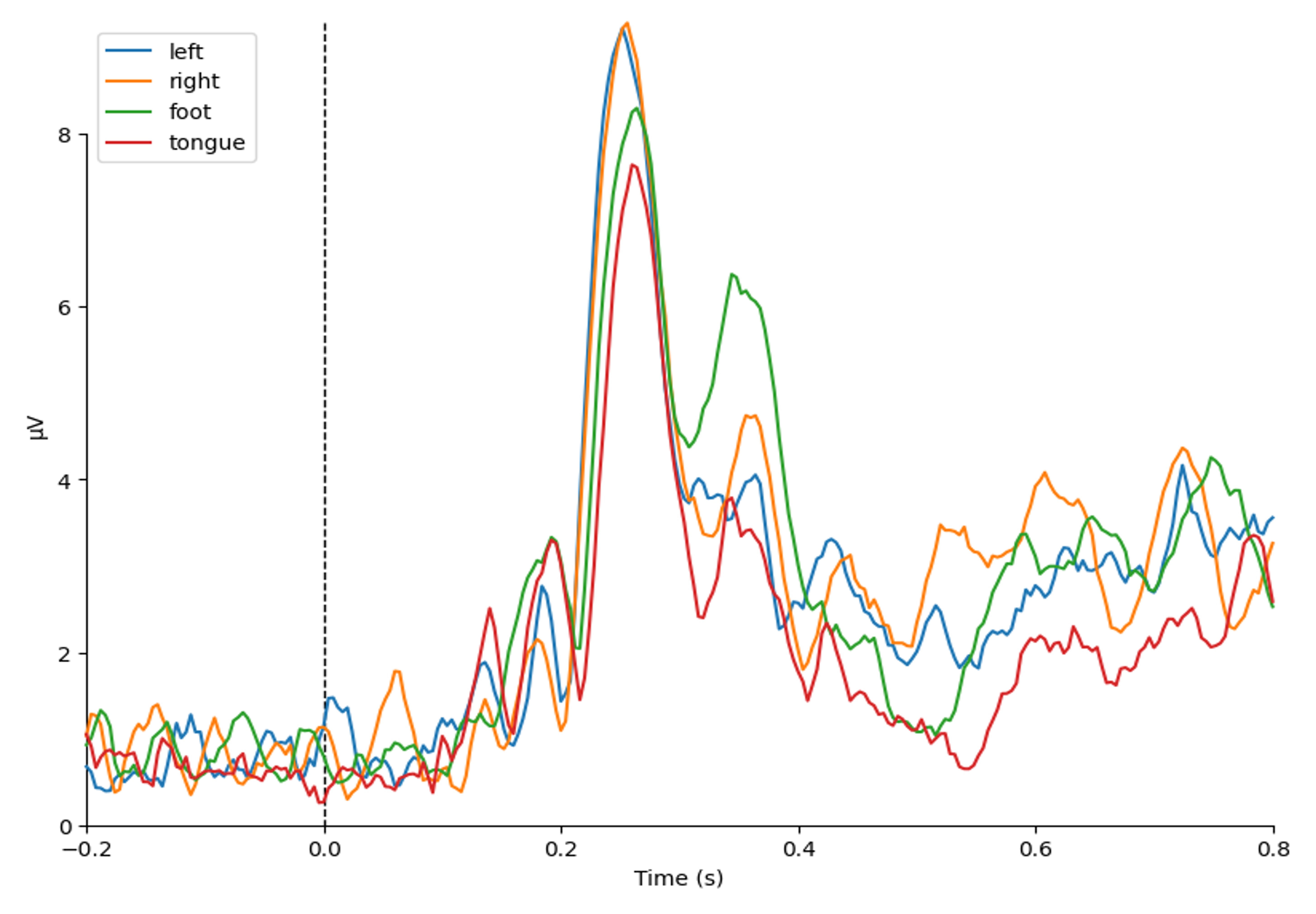}
\caption{Averaged event-related potentials for MI tasks.}
\label{fig3}
\end{figure}

The given data files are in General Data Format (GDF) and this data includes event markers for trial onset, cue presentation, artifact rejection, and run boundaries. Event types, for example 769-772, correspond to the four MI classes, while 1023 marks trials with artifacts. Fig. \ref{fig2} depicts the illustration of the temporal sequence of event IDs across the session, and Fig. \ref{fig3} depicts distinct event-related potential patterns for each motor imagery condition such as left, right, feet, tongue movement. This dataset serves as a standard benchmark for evaluating MI-based EEG decoding, spatial filtering, and feature extraction algorithms in BCI research.

\section{Preprocessing}
In the preprocessing of the BCICIV-2a EEG dataset, we first ensure that the extracted neural signatures are clean, temporally aligned, and physiologically meaningful for downstream machine learning. We have 22-channel EEG signals sampled at 250 Hz; therefore, we preprocess the raw data carefully with several structured steps to reduce noise and enhance task-related discriminative patterns. First step, all EEG signals are band-pass filtered from 7 to 35 Hz using a zero-phase Butterworth filter to retain the dominant oscillatory rhythms such as theta, alpha, beta, and low-gamma while we remove slow drifts and high-frequency muscle artifacts. Line noise at 50 or 60 Hz is suppressed by using a notch filter and to ensure inter-channel comparability during processing the data, each channel is standardized through z-score normalization, which reduces variability across sessions and subjects. Trials are segmented into fixed-length epochs corresponding to the motor-imagery cue intervals, and we ensure that each sample precisely reflects the period of neural activation. We suppress the artifact by using either Independent Component Analysis (ICA) or automated rejection metrics from MNE in order to remove blink, muscle, and electrode-movement components. After cleaning the artifact, each trial is transformed into feature space by computing band-power features for theta, alpha, beta, and gamma. We later use Common Spatial Pattern (CSP) filters to maximize class-specific variance and time-domain statistics such as mean, variance, entropy, and kurtosis across the 22 channels. All features are concatenated to form a structure, and labels are encoded according to the four MI classes. Lastly, the dataset is split into training and testing sets using stratified sampling to preserve class balance. This preprocessing ensures robustness, noise suppression, and physiological interpretability, which enable accurate EEG-based classification.

\section{Description of the Models}
In this work, we employ a 6 different machine-learning and deep-learning models to evaluate classification performance on the BCICIV-2a motor-imagery dataset.

\subsection{Convolutional Neural Network (CNN)}
The Convolutional Neural Network (CNN) \cite{b9} is a neural network-based model that is employed to capture local spatial patterns present in the multichannel EEG signals. CNNs can learn discriminative features, including frequency-specific activations and spatial correlations between electrodes by applying convolutional filters across channels. CNN is particularly effective in reducing noise sensitivity and automatically extracting task-relevant representations without requiring extensive handcrafted feature engineering, which makes it well-suited for EEG-based MI classification.

\subsection{Long Short-Term Memory (LSTM)}
Generally, the Long Short-Term Memory (LSTM) \cite{b10} network is utilized to model the temporal dynamics inherent in EEG signals. LSTM includes gated memory units that help the network to retain long-range temporal dependencies so that we can make them effective for capturing sequential patterns associated with MI tasks. By learning both short- and long-term relationships in the time series, LSTM networks that can effectively help to capture sequential or temporal features.

\subsection{EEGNet Model}
EEGNet \cite{b11} is a most useful model, especially for the EEG signal classification. This model is a compact, domain-optimized deep neural architecture specifically designed for EEG signal classification. EEGNet has a combination of temporal convolution, depthwise spatial convolution, and separable convolution layers to efficiently learn frequency-specific and spatially localized patterns across electrodes. The model introduces significantly fewer parameters than conventional CNNs, which allows it to generalize well on small EEG datasets while maintaining high accuracy and interpretability.

\subsection{CNN-LSTM Hybrid Model}
The CNN-LSTM hybrid model \cite{b12} performs with the strengths of both convolutional and recurrent architectures. The CNN component extracts spatial and spectral features from the EEG signals, while the LSTM layer models their temporal evolution across time. This combination allows to make the hybrid model simultaneously for capturing spatial dependencies between channels and temporal dependencies across sequential windows, which provides a comprehensive representation of EEG dynamics. Moreover, the CNN-LSTM model is particularly effective for complex MI tasks that require both spatial discrimination and temporal reasoning.

\subsection{Random Forest (RF) Classifier}
The Random Forest classifier \cite{b13} is an ensemble learning model that is composed of multiple decision trees trained on bootstrapped subsets of the data. Each tree independently learns nonlinear decision boundaries, and the ensemble aggregates their outputs via majority voting, resulting in improved stability and generalization. Random Forests are resilient to noise, robust to overfitting, and well-suited for handling the high-dimensional handcrafted EEG features used in this paper.

\subsection{Support Vector Machine (SVM)}
Support Vector Machine (SVM) \cite{b14} is a powerful discriminative classifier that constructs an optimal hyperplane maximizing the margin between classes in a transformed feature space. By using kernel functions such as RBF, SVM effectively handles nonlinear separability and high-dimensional EEG feature representations.  

\section{Model Deployment, Experimental Setup and Training}
\subsection{Experimental Setup}
We conduct all experiments in a Python-based computational environment \cite{b16}, and we configure to support EEG signal processing, classical ML models, and DL models. The environment was implemented using Google Colab, that provides GPU access when training deep models such as CNN, LSTM, EEGNet, and CNN-LSTM hybrid. Required scientific libraries are installed before the experiment, including NumPy, Pandas, and Matplotlib for the computation and visualization. MNE is used for loading EEG raw data, preprocessing, filtering, and scikit-learn is used for classical models such as SVM, Random Forest, and for functions like feature scaling, train–test splitting, and metric evaluation. We implement DL models with the help of TensorFlow and Keras, providing optimized GPU-based training capabilities. Additional used libraries such as Seaborn,  scikit-plot and Matplotlib are utilized for visualization and explainability. FastAPI, Uvicorn, nest-asyncio libraries are utilized for the API deployment. This setup ensures the reliability, scalability, and ease of replication for all EEG classification analyses performed in this paper.

\subsection{Training Configuration}
All DL-based models in this paper are trained using a consistent and well-structured configuration to ensure stability, reproducibility, and optimal convergence across experiments. TABLE~\ref{tab:1} summarizes some essential hyperparameters that used throughout the training process.

\begin{table}[!t]
\caption{Training Configuration for EEG Classification Models}
\label{tab:1}
\centering
\begin{adjustbox}{max width=\linewidth}
\begin{tabular}{|l|l|}
\hline
\textbf{Config.} & \textbf{Value} \\ \hline
Batch Size & 32 \\ \hline
Epochs & 200 \\ \hline
Optimizer & Adam \\ \hline
Learning Rate & 0.001 \\ \hline
Loss Function & Categorical Cross-Entropy \\ \hline
Dropout Ratio & 0.3 \\ \hline
Weight Initialization & Xavier \\ \hline
Regularization & L2 Weight Decay (0.0005) \\ \hline
Early Stopping & Patience = 15 epochs \\ \hline
Validation Split & 20\% \\ \hline
\end{tabular}
\end{adjustbox}
\end{table}

DL-based models such as CNN, LSTM, EEGNet, and CNN-LSTM are trained by using the Adam optimizer, which provides adaptive learning rate (LR) adjustment and stable gradient flow for EEG time-series data. We use a LR of 0.001 for a good balance between convergence speed and stability. Categorical Cross-Entropy is applied as a loss function for our multi-class classification tasks. To reduce the overfitting issue in EEG analysis due to limited sample size, each model incorporates a dropout ratio of 0.3 and also applies to fully connected layers to enhance model generalization. Additionally, L2 weight decay of 0.0005 is utilized to trainable layers to penalize overly complex weight configurations. Xavier initialization is used to stabilize the activation distributions during early training stages. For validating the experiment, we use 20\% data for the validation, and we also deploy early stopping technique with a patience of 15 epochs that ensure that the model is capable to handle overfit. 

In TABLE~\ref{tab:2}, we present the top 10 most important features identified by the Random Forest classifier based on feature importance scores derived from the trained model. Each feature index corresponds to a specific extracted EEG attribute, such as band power, temporal statistics, Common Spatial Pattern (CSP), or spatial–frequency representations, used during training. The importance scores quantify how much each feature contributes to the decision-making process of models, with higher scores indicating greater influence on classification results. It is noted that the top-ranked features, 284, 283, 295, and 296, exhibit higher importance values and these features suggest that these EEG-derived components capture the most discriminative patterns for distinguishing between the four MI tasks. It also provides interpretability for our ML models. Random Forest allows us to explicitly evaluate the contribution of features during the implementation of DL-based models. The table helps to identify which aspects of the EEG signals, specific frequency bands, temporal windows, or spatial channels, play the most significant role in classification.

\begin{table}[!t]
\caption{Top 10 Most Important Features Identified by the Random Forest Model}
\label{tab:2}
\centering
\begin{adjustbox}{max width=\linewidth}
\begin{tabular}{|c|c|c|}
\hline
\textbf{Rank} & \textbf{Feature Index} & \textbf{Importance Score} \\ \hline
1 & Feature 284 & 0.0152 \\ \hline
2 & Feature 283 & 0.0150 \\ \hline
3 & Feature 295 & 0.0149 \\ \hline
4 & Feature 296 & 0.0116 \\ \hline
5 & Feature 271 & 0.0101 \\ \hline
6 & Feature 287 & 0.0099 \\ \hline
7 & Feature 299 & 0.0092 \\ \hline
8 & Feature 272 & 0.0084 \\ \hline
9 & Feature 291 & 0.0083 \\ \hline
10 & Feature 288 & 0.0082 \\ \hline
\end{tabular}
\end{adjustbox}
\end{table}

\section{Results and Evaluations}
In this section, we exhibit an in-depth quantitative and qualitative results and evaluation of all models in terms of accuracy, precision, recall, F1-score, and confusion matrix analysis. The comparison includes six DL and ML models, CNN, LSTM, EEGNet, Hybrid CNN-LSTM, Random Forest, and SVM.

\subsection{Quantitative results}
TABLE~\ref{tab:3} provides the performance of all used models in terms of several important evaluation metrics. We can see that the hybrid CNN-LSTM model achieves the highest overall performance with an accuracy of 0.6223, precision of 0.6318, recall of 0.6223, and F1-score of 0.6261. This superior performance shows that it is capable to capture both spatial dependencies by using CNN layers and temporal dynamics by using LSTM layers in EEG signals.

\begin{figure}[!t]
\centering
\includegraphics[width=\columnwidth]{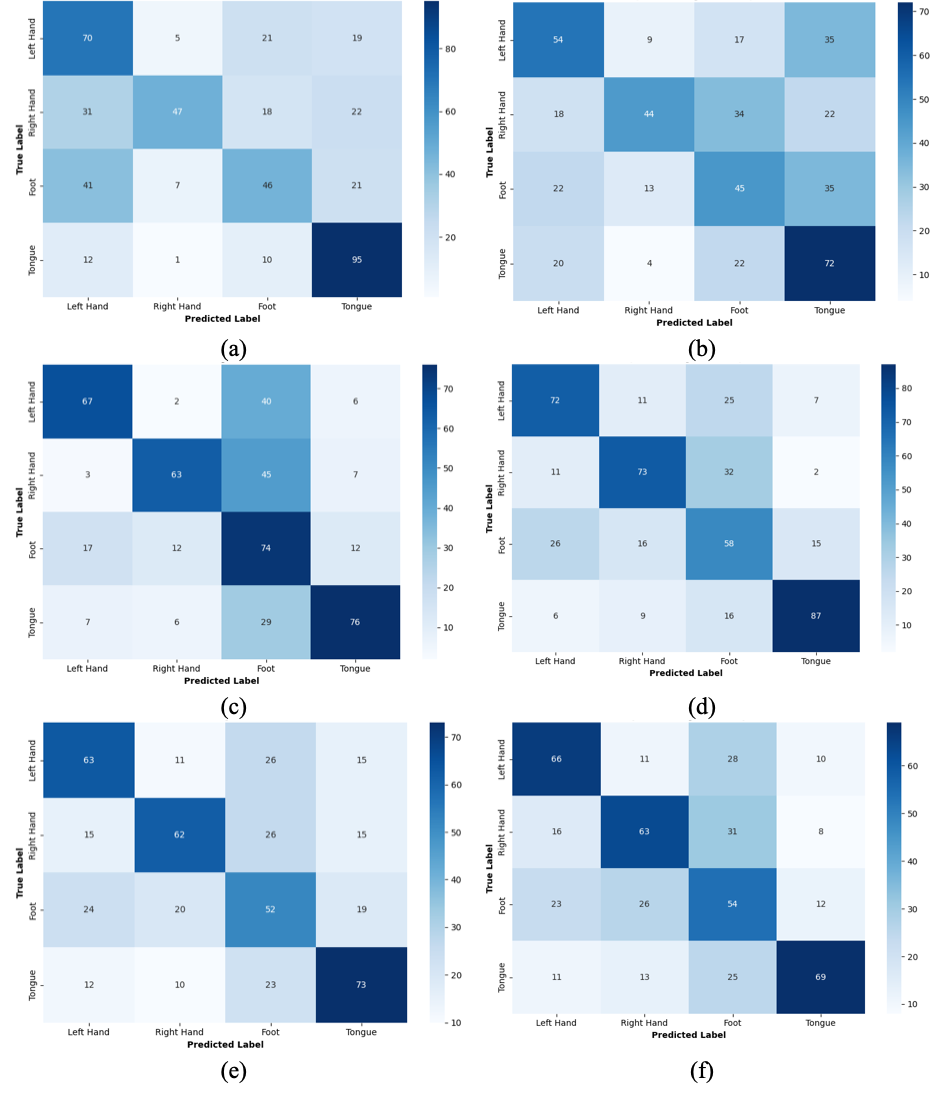}
\caption{Confusion metrics for (a) CNN, (b) LSTM, (c) EEGNet, (d) hybrid CNN-LSTM, (e) Random Forest, and (f) SVM}
\label{fig4}
\end{figure}

Fig. \ref{fig4} depicts confusion matrices for all models, offering a deeper understanding of class-specific behavior. Based on the confusion matrices, we see that CNN performs well on Tongue and Left-hand movement classes but struggles significantly with Feet movement class. This suggests that spatial filters alone may be insufficient for modeling temporal dependencies in motor-imagery EEG. LSTM exhibits the weakest performance, heavily confusing Feet with Right hand and Tongue movement. Perhaps, this is expected due to the sensitivity of LSTM to noisy temporal dynamics without sufficient spatial filtering. EEGNet exhibits a balanced performance across classes, particularly improving the predictions of Feet and Tongue movement compared to CNN. The hybrid CNN-LSTM model produces the cleanest confusion matrix, significantly reducing misclassifications for Left, Right, and Tongue movement. Random Forest shows scattered confusion patterns, with notable confusion between Left-hand and Feet, while SVM demonstrates more structured decision boundaries, performing better on Tongue movement but failing to separate Feet and Right hand reliably. 

\begin{figure}[!t]
\centering
\includegraphics[width=\columnwidth]{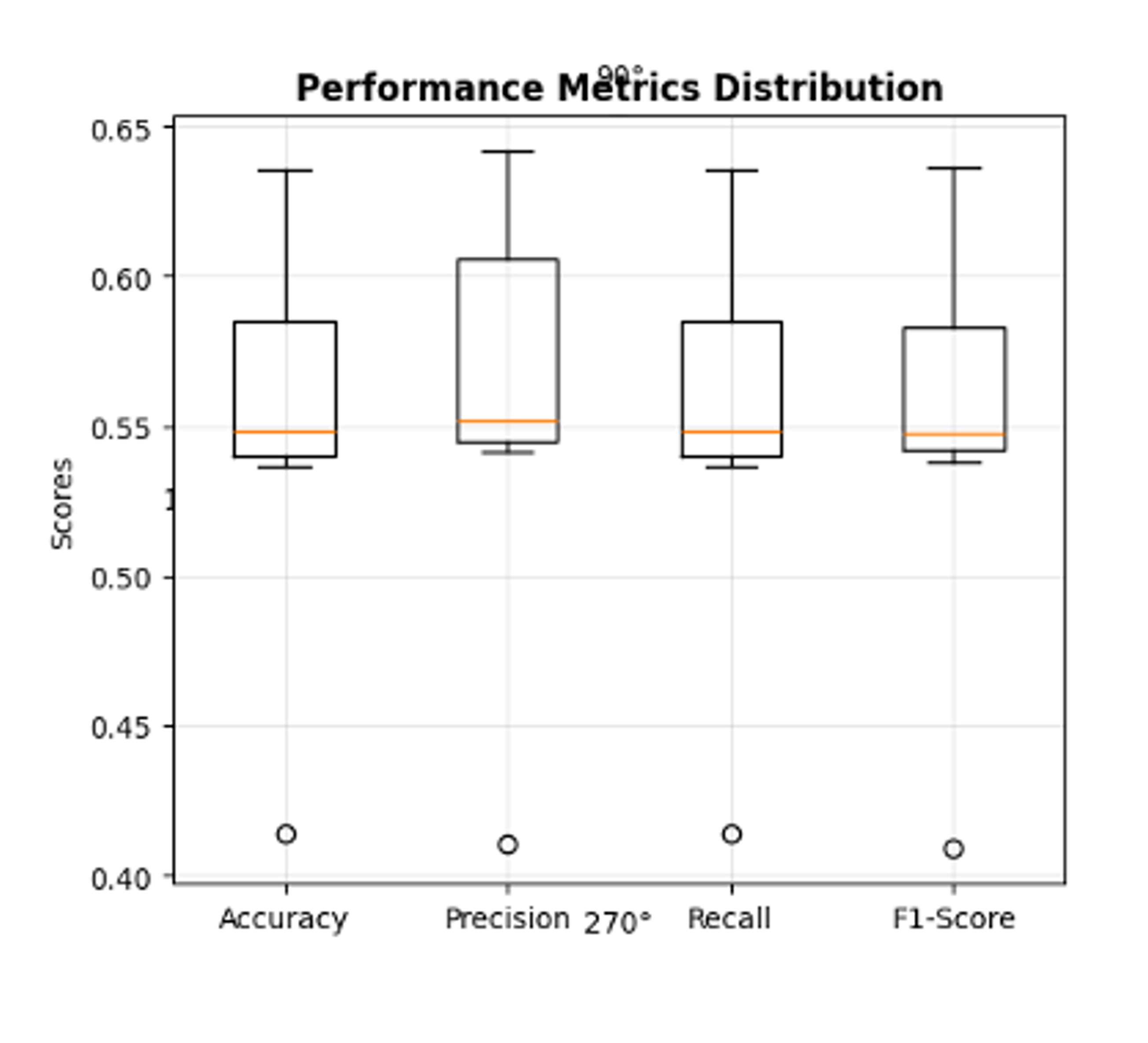}
\caption{Peformance metrics distribution}
\label{fig5}
\end{figure}

Fig. \ref{fig5} illustrates the distribution of accuracy, precision, recall, and F1-scores across all models. It is seen from the distribution analysis that hybrid CNN-LSTM achieves high accuracy making them more reliable for real-world BCI applications where consistent class-wise performance is essential.

\begin{table}[!t]
\caption{Performance comparison of all models}
\label{tab:3}
\centering
\begin{adjustbox}{max width=\linewidth}
\begin{tabular}{|l|c|c|c|c|}
\hline
\textbf{Model} & \textbf{Accuracy} & \textbf{Precision} & \textbf{Recall} & \textbf{F1-Score} \\ \hline
CNN & 0.5536 & 0.5832 & 0.5536 & 0.5452 \\ \hline
LSTM & 0.4614 & 0.4813 & 0.4614 & 0.4595 \\ \hline
EEGNet & 0.6009 & \textcolor{red}{0.6558} & 0.6009 & 0.6132 \\ \hline
Hybrid CNN-LSTM & \textcolor{red}{0.6223} & 0.6318 & \textcolor{red}{0.6223} & \textcolor{red}{0.6261} \\ \hline
Random Forest & 0.5365 & 0.5414 & 0.5365 & 0.5380 \\ \hline
SVM & 0.5408 & 0.5546 & 0.5408 & 0.5455 \\ \hline
\end{tabular}
\end{adjustbox}
\end{table}

\subsection{Qualitative analysis and Model Interpretability}
We present a detailed qualitative analysis to examine individual prediction behaviours of the models, with a particular focus on the best-performing hybrid CNN-LSTM model. Case-based evaluation in TABLE~\ref{tab:4} describes three different categories of predictions, high-confidence correct predictions, where the model assigns confidence above 0.99 for accurately predicted samples such as Feet and Tongue, low-confidence correct predictions, where the model made correct decisions despite uncertainty that indicates borderline EEG patterns, and high-confidence wrong predictions that represents critical errors where the model was strongly confident yet predicted the incorrect class. Moreover, these cases can highlight potential feature overlaps, class ambiguity, or systematic bias in the representation space. Such analysis can provide deeper insight into the reliability and robustness of the model beyond cumulative accuracy.

\begin{table*}[!t]
\caption{Case study results for the best-performing hybrid CNN-LSTM model}
\label{tab:4}
\centering
\begin{adjustbox}{max width=\linewidth}
\begin{tabular}{|l|c|c|c|c|l|}\hline

\textbf{Category} & \textbf{Sample ID} & \textbf{True Label} & \textbf{Predicted Label} & \textbf{Confidence} & \textbf{Comments} \\\hline 
High-Confidence Correct & 0 & Feet & Feet & 0.9988 & Strong correct prediction \\\hline 
High-Confidence Correct & 1 & Tongue & Tongue & 0.9997 & Strong correct prediction \\\hline 
High-Confidence Correct & 2 & Tongue & Tongue & 1.0000 & Perfect confidence \\\hline 
Low-Confidence Correct & 21 & Left & Left & 0.5756 & Borderline correct \\\hline 
Low-Confidence Correct & 46 & Feet & Feet & 0.3724 & Uncertain correct \\\hline 
Low-Confidence Correct & 48 & Feet & Feet & 0.5092 & Moderately confident \\\hline 
High-Confidence Wrong & 3 & Left & Tongue & 0.9941 & Critical model failure \\\hline 
High-Confidence Wrong & 5 & Left & Tongue & 0.8089 & Overconfident misclassification \\\hline 
High-Confidence Wrong & 6 & Right & Foot & 0.9740 & Overconfident misclassification \\ \hline 
\end{tabular}
\end{adjustbox}
\end{table*}

\subsubsection{Comprehensive Error Analysis for Interpretability}
We now show the comprehensive error assessment that is performed for all models, including CNN, LSTM, EEGNet, hybrid CNN-LSTM, Random Forest, and SVM. Error rates are computed per class and showed that the Feet class consistently exhibited the highest error for all implemented models. We can demonstrate the difficulty of distinguishing feet-related motor imagery in EEG signals from TABLE~\ref{tab:5} and~\ref{tab:6}. The hybrid CNN-LSTM achieves the lowest error rates overall, particularly for Left hand with the error rate of 0.2783 and Right hand with the error rate of 0.3559 classes. From TABLE~\ref{tab:6}, frequent confusions such as from Feet to Left, from Right to Feet, and from Tongue to Feet highlight systematic inter-class overlap. These trends form TABLE~\ref{tab:6} depicts the inherent challenge of decoding motor imagery EEG patterns, enabling targeted future improvements.

\begin{table}[!t]
\caption{Class-wise error rates for all models}
\label{tab:5}
\centering
\begin{adjustbox}{max width=\linewidth}
\begin{tabular}{|l|c|c|c|c|}
\hline
\textbf{Model} & \textbf{Left} & \textbf{Right} & \textbf{Foot} & \textbf{Tongue} \\ \hline
CNN & 0.3130 & 0.4915 & 0.6261 & \textcolor{red}{0.2373} \\ \hline
LSTM & 0.4783 & 0.4915 & 0.7391 & 0.6356 \\ \hline
EEGNet & 0.4696 & 0.5000 & \textcolor{red}{0.3565} & 0.3220 \\ \hline
Hybrid CNN-LSTM & \textcolor{red}{0.2783} & \textcolor{red}{0.3559} & 0.5130 & 0.3136 \\ \hline
Random Forest & 0.4522 & 0.4746 & 0.5478 & 0.3814 \\ \hline
SVM & 0.4261 & 0.4661 & 0.5304 & 0.4153 \\ \hline
\end{tabular}
\end{adjustbox}
\end{table}

\begin{table*}[!t]
\caption{Frequent misclassification trends across models}
\label{tab:6}
\centering
\footnotesize
\setlength{\tabcolsep}{4pt}
\renewcommand{\arraystretch}{1.15}
\begin{tabularx}{\textwidth}{|l|>{\centering\arraybackslash}X|c|>{\centering\arraybackslash}X|c|>{\centering\arraybackslash}X|c|}
\hline
\textbf{Model} &
\textbf{Most Frequent\newline Misclassification 1} & \textbf{Count} &
\textbf{Most Frequent\newline Misclassification 2} & \textbf{Count} &
\textbf{Most Frequent\newline Misclassification 3} & \textbf{Count} \\ \hline
CNN & Feet \(\to\) Left & 34 & Feet \(\to\) Tongue & 26 & Left \(\to\) Feet & 25 \\ \hline
LSTM & Feet \(\to\) Right & 39 & Tongue \(\to\) Right & 32 & Right \(\to\) Tongue & 30 \\ \hline
EEGNet & Right \(\to\) Feet & 48 & Left \(\to\) Feet & 40 & Tongue \(\to\) Feet & 21 \\ \hline
Hybrid CNN-LSTM & Feet \(\to\) Left & 32 & Right \(\to\) Feet & 24 & Tongue \(\to\) Feet & 20 \\ \hline
Random Forest & Left \(\to\) Feet & 26 & Right \(\to\) Feet & 26 & Feet \(\to\) Left & 24 \\ \hline
SVM & Right \(\to\) Feet & 31 & Left \(\to\) Feet & 28 & Feet \(\to\) Right & 26 \\ \hline
\end{tabularx}
\end{table*}

\subsubsection{Confidence and Calibration Analysis for Interpretability}
Confidence calibration is evaluated to determine whether model probabilities reflect true correctness likelihood. In TABLE~\ref{tab:7}, The hybrid CNN-LSTM achieves an overall accuracy of 0.6352 with an expected calibration error of 0.2366. We can see from the result that the calibration error indicates moderate overconfidence. Calibration analysis helps identify the reliability of output probabilities, which is essential for real-world BCI applications where wrong; however, confident predictions may lead to incorrect device actions. 

\begin{figure}[!t]
\centering
\includegraphics[width=\columnwidth]{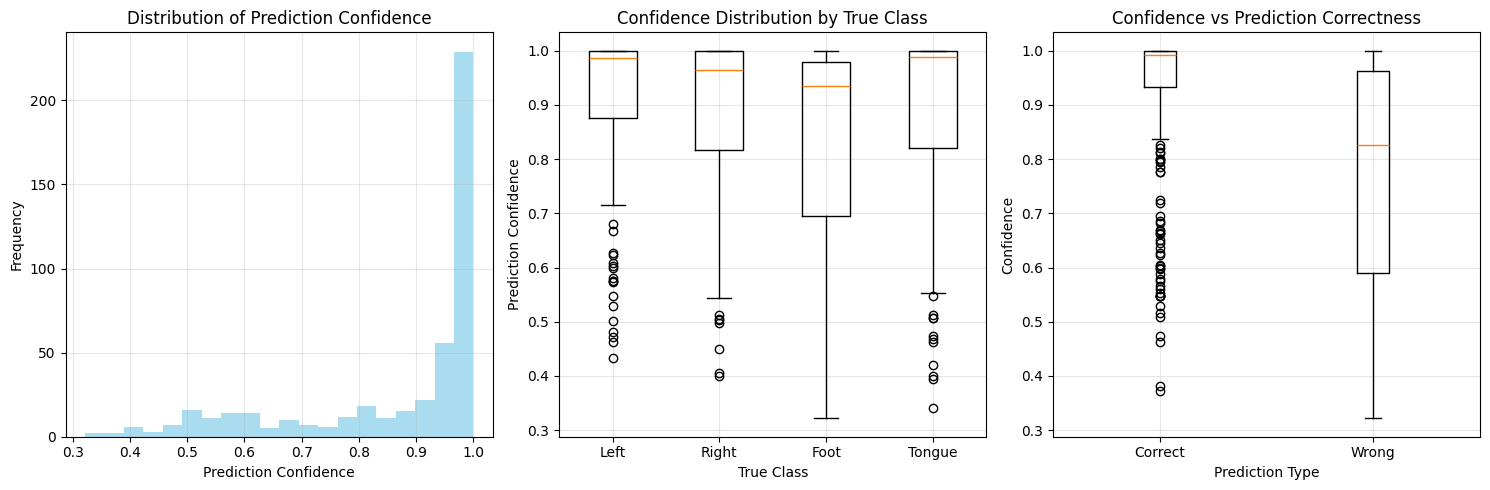}
\caption{Distribution of prediction, confidence distribution of true class and confidence vs. prediction correctness}
\label{fig6}
\end{figure}

Fig. \ref{fig6} presents a detailed analysis of the prediction of model confidence across the entire test set. The first subplot shows the overall distribution of prediction confidence that depicts a strong right skew where a large portion of predictions lie between 0.9 and 1.0, indicating that the model is generally highly confident in its outputs. The second subplot illustrates confidence distribution by true class that demonstrates the Left, Right, and Tongue classes and also exhibits consistently high confidence values, whereas the Feet class shows greater variability and noticeably lower median confidence, reflecting its higher misclassification rate observed in earlier analyses. The third subplot compares confidence between correct and incorrect predictions, and it shows the correct predictions cluster around very high confidence that close to 1.0, while incorrect predictions display a broader spread, with many wrong predictions still make at relatively high confidence levels. This pattern highlights the systematic overconfidence of model, where poor calibration causes incorrect decisions to be assigned unjustifiably high confidence scores. Fig. \ref{fig6} provides a comprehensive overview of prediction certainty, class-wise confidence behaviour, and the reliability of the confidence estimates of the model.

\begin{figure*}[!t]
\centering
\includegraphics[width=0.9\textwidth]{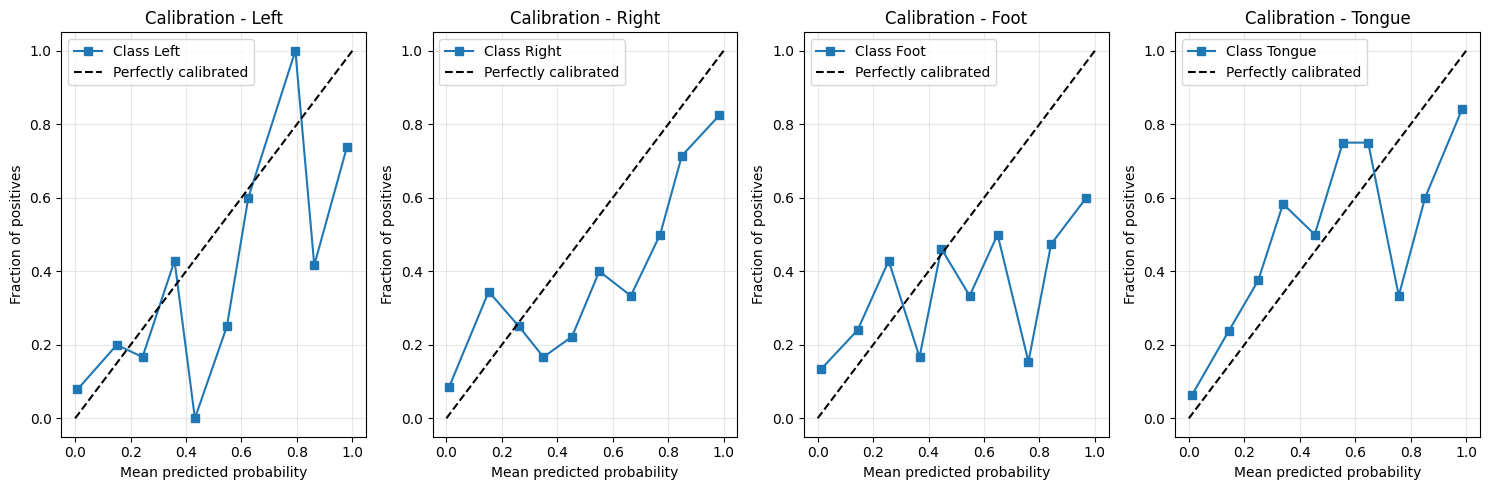}
\caption{Calibration analysis on all classes}
\label{fig7}
\end{figure*}

The calibration plots in Fig. \ref{fig7} illustrate the relationship between the predicted probabilities and the actual fraction of correct predictions for each MI class, Left, Right, Feet, and Tongue. The dashed diagonal line represents perfect calibration, wherein model confidence exactly matches true accuracy. Based on all four subplots, the hybrid CNN-LSTM model shows varying degrees of miscalibration, such as predictions for Left and Right classes tend to be moderately overconfident, especially at higher probability bins, while the Feet class exhibits the most irregular calibration behaviour with inconsistent alignment across probability ranges. In contrast, the Tongue class depicts comparatively better calibration, with points following the ideal diagonal more closely at mid-to-high confidence levels. Overall, Fig. \ref{fig7} highlights that the predicted probabilities of model do not perfectly correspond to actual correctness, revealing systematic overconfidence and emphasizing the need for calibration-aware evaluation in EEG motor-imagery classification.

\begin{table}[!t]
\caption{Calibration metrics for hybrid CNN-LSTM}
\label{tab:7}
\centering
\begin{adjustbox}{max width=\linewidth}
\begin{tabular}{|l|c|}
\hline
\textbf{Calibration Metric} & \textbf{Value} \\ \hline
Average Confidence & 0.8718 \\ \hline
Overall Accuracy & 0.6352 \\ \hline
Expected Calibration Error (ECE) & 0.2366 \\ \hline
\end{tabular}
\end{adjustbox}
\end{table}

\subsubsection{Statistical Analysis}
In TABLE~\ref{tab:8}, statistical analysis is also applied to the best model hybrid CNN-LSTM to understand how different EEG features contribute to predictions. The model exhibits an average prediction confidence of 0.8424, with varying confidence across classes. The Left and Right classes show the highest confidence scores 0.8539 and 0.8464, respectively, whereas Feet samples had slightly lower confidence score 0.7719, reflecting the class’s higher misclassification rate.

\begin{table}[!t]
\caption{Statistical Analysis for the best model hybrid CNN-LSTM model}
\label{tab:8}
\centering
\begin{adjustbox}{max width=\linewidth}
\begin{tabular}{|l|c|}
\hline
\textbf{Metric} & \textbf{Value} \\ \hline
Average Prediction Confidence & 0.8424 \\ \hline
Confidence Std. Deviation & 0.1865 \\ \hline
Avg. Confidence (Left) & 0.8539 \\ \hline
Avg. Confidence (Right) & 0.8464 \\ \hline
Avg. Confidence (Foot) & 0.7719 \\ \hline
Avg. Confidence (Tongue) & 0.8959\\ \hline
\end{tabular}
\end{adjustbox}
\end{table}

\subsection{Ablation Study and Hyperparameter Tunning}
\begin{figure}[!t]
\centering
\includegraphics[width=\columnwidth]{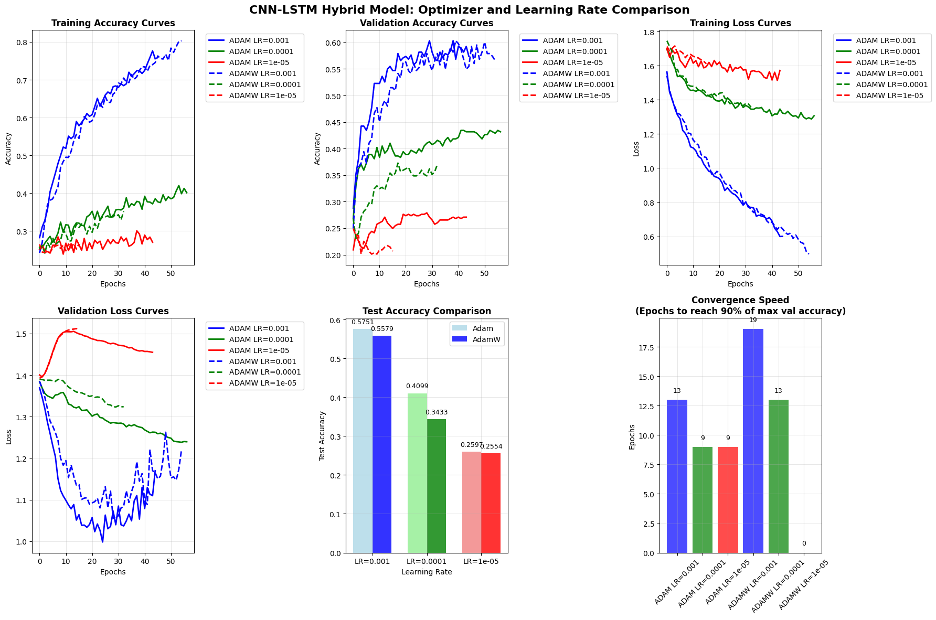}
\caption{Hyperparameter tuning of the best performed model hybrid CNN-LSTM}
\label{fig8}
\end{figure}

We conduct a systematic hyperparameter tuning experiment evaluating two optimizers, Adam and AdamW, across three learning rates each, 0.001, 0.0001, 1e–05, to identify the optimal training configuration for the CNN-LSTM Hybrid model. The results from TABLE~\ref{tab:9} and Fig. \ref{fig8} clearly demonstrate that both the optimizer choice and learning rate exert a substantial influence on convergence behaviour, stability, and final accuracy. Among all configurations, Adam with a learning rate of 0.001 achieved the highest performance for a training accuracy of 0.7764, validation accuracy of 0.6032, and test accuracy of 0.5751. This setting not only provides the strongest generalization but also exhibits the fastest and most stable convergence, as reflected in the training and validation accuracy curves. Lower learning rates, 0.0001 and 1e–05, led to underfitting for both optimizers that significantly reduce performance and slower convergence. AdamW shows slightly decreased test accuracy across all learning rates compared to Adam, but its best configuration for AdamW optimizer and LR of 0.001, test accuracy is 0.5579 remains inferior to the best performance for Adam optimizer. The convergence-speed analysis further confirms that LR for Adam is 0.001 which reaches 90\% of its maximum validation accuracy in far fewer epochs than other hyperparameters. In TABLE~\ref{tab:9} and Fig. \ref{fig8}, it is seen from the experiment of hyperparameter tuning that also help to perform ablation study of the best performed model and we see a moderately high learning rate combined with Adam and LR 0.001 that provide the most effective balance between learning speed, gradient stability, and classification accuracy for the hybrid CNN-LSTM on EEG motor imagery data.

\begin{table}[!t]
\caption{Detailed results, experiment with ablation study in terms of optimizer and learning late}
\label{tab:9}
\centering

\footnotesize
\setlength{\tabcolsep}{2.5pt}
\renewcommand{\arraystretch}{1.12}
\begin{tabularx}{\columnwidth}{|l|>{\centering\arraybackslash}X|>{\centering\arraybackslash}X|>{\centering\arraybackslash}X|>{\centering\arraybackslash}X|}
\hline
\textbf{Optimizer} & \textbf{Learning Rate (LR)} & \textbf{Train Accuracy} & \textbf{Validation Accuracy} & \textbf{Test Accuracy} \\ \hline
ADAM & 0.001 & 0.7764 & 0.6032 & 0.5751 \\ \hline
ADAM & 0.0001 & 0.4197 & 0.4343 & 0.4099 \\ \hline
ADAM & 0.00001 & 0.3002 & 0.2788 & 0.2597 \\ \hline
ADAMW & 0.001 & 0.8032 & 0.6032 & 0.5579 \\ \hline
ADAMW & 0.0001 & 0.3519 & 0.3727 & 0.3433 \\ \hline
ADAMW & 0.00001 & 0.2666 & 0.2493 & 0.2554 \\ \hline
\end{tabularx}

\end{table}

\subsection{Deployment using FastAPI and Comparison}

\begin{figure}[!t]
\centering
\includegraphics[width=\columnwidth]{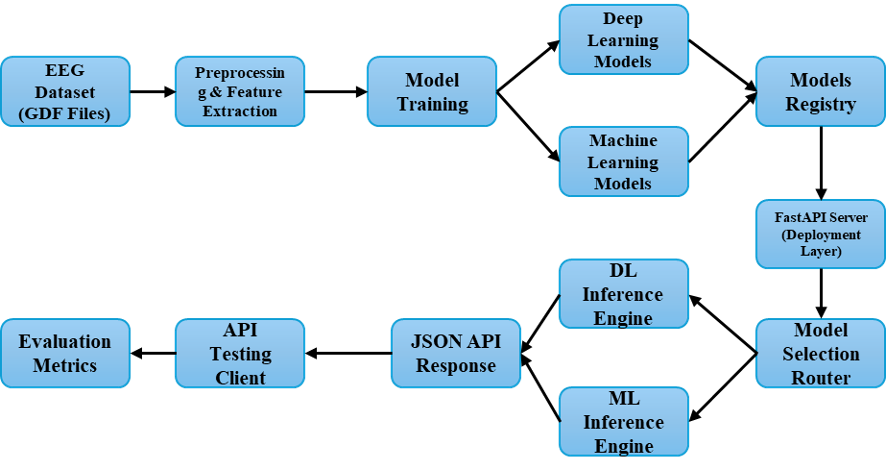}
\caption{Pipeline of Deployment using FastAPI}
\label{fig9}
\end{figure}

Fig. \ref{fig9} illustrates a pipeline of the complete deployment for EEG motor imagery classification framework using FastAPI. The pipeline starts with the raw EEG signals stored in GDF format, which are first processed through standard preprocessing and feature extraction stages, such as, filtering, epoching, and feature normalization. Then, the processed data are used for model training, where deep learning models, CNN, LSTM, EEGNet, and Hybrid CNN-LSTM and traditional machine learning models, Random Forest and SVM, are trained within the Google Colab environment. After training the dataset, all models are stored in a centralized model registry, enabling dynamic model access during deployment. The FastAPI server acts as the deployment layer, exposing RESTful endpoints that accept client requests and route them to the appropriate inference engine based on the selected model type.

\begin{figure}[!t]
\centering
\includegraphics[width=\columnwidth]{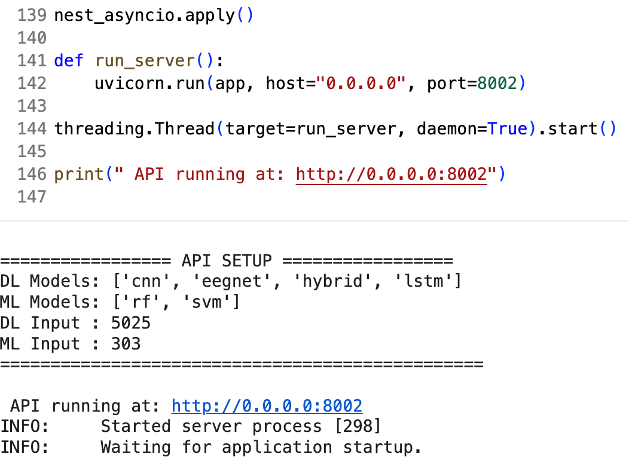}
\caption{FastAPI server initialization and multi-model deployment configuration for EEG motor imagery classification}
\label{fig10}
\end{figure}

Fig. \ref{fig10} shows the FastAPI server initialization and multi-model deployment configuration. During inference, incoming API requests are handled by a model selection router, which distinguishes between deep learning and machine learning models. Deep learning models utilize a dedicated DL inference engine, where input EEG trials are reshaped into three-dimensional tensors and passed through the trained neural networks to generate softmax probabilities. In contrast, machine learning models employ an ML inference engine, where feature vectors are directly processed using classical prediction functions. The inference results are returned to the client as a JSON API response containing the predicted class and corresponding probability scores. Finally, an API testing client evaluates the deployed models, and standard evaluation metrics, such as accuracy, precision, recall, and F1-score, are computed to assess deployment performance.

TABLE~\ref{tab:10} presents a detailed performance comparison between local (without API) execution and FastAPI-based deployment for all six models. The results demonstrate that API deployment preserves model performance with only minor variations across metrics. For all models, the performance metrices are very slightly reduced after deployment which ultimately indicate stable and consistent inference behavior under the API framework. The Hybrid CNN-LSTM model also maintains competitive performance, with marginal differences attributed to runtime preprocessing and serialization overhead. In contrast, the LSTM model shows a modest performance drop during API execution, which can be explained by its higher sensitivity to temporal input variations and runtime reshaping operations.

For traditional machine learning models, namely Random Forest and SVM, the performance remains nearly identical before and after API deployment, confirming that the FastAPI framework introduces negligible inference overhead for classical models. Overall, the comparison verifies that FastAPI enables a robust, scalable, and model-agnostic deployment strategy without compromising classification performance. These results highlight the practicality of integrating FastAPI for real-time EEG-based BCI applications, where reliable deployment and consistent inference are critical.

\begin{table}[!t]
\caption{Performance comparison of without API and API deployment for all six models}
\label{tab:10}
\centering

\footnotesize
\setlength{\tabcolsep}{2.5pt}
\renewcommand{\arraystretch}{1.12}
\begin{tabularx}{\columnwidth}{|>{\raggedright\arraybackslash}X|c|c|c|c|}
\hline
\textbf{Model} & \textbf{Accuracy} & \textbf{Precision} & \textbf{Recall} & \textbf{F1-Score} \\ \hline
CNN (without API) & 0.5536 & 0.5832 & 0.5536 & 0.5452 \\ \hline
CNN (in API) & 0.5536 & 0.5818 & 0.5530 & 0.5444 \\ \hline
LSTM (without API) & 0.4614 & 0.4813 & 0.4614 & 0.4595 \\ \hline
LSTM (in API) & 0.4614 & 0.4807 & 0.4610 & 0.4592 \\ \hline
EEGNet (without API) & 0.6009 & 0.6558 & 0.6009 & 0.6132 \\ \hline
EEGNet (in API) & 0.6009 & 0.6545 & 0.6010 & 0.6126 \\ \hline
Hybrid CNN-LSTM (without API) & 0.6223 & 0.6318 & 0.6223 & 0.6261 \\ \hline
Hybrid CNN-LSTM (in API) & 0.6223 & 0.6306 & 0.6216 & 0.6252 \\ \hline
Random Forest (without API) & 0.5365 & 0.5414 & 0.5365 & 0.5380 \\ \hline
Random Forest (in API) & 0.5365 & 0.5406 & 0.5360 & 0.5373 \\ \hline
SVM (without API) & 0.5408 & 0.5546 & 0.5408 & 0.5455 \\ \hline
SVM (in API) & 0.5408 & 0.5424 & 0.5402 & 0.5411 \\ \hline
\end{tabularx}

\end{table}

\section{Conclusion}
This paper has provided a thorough investigation into EEG motor-imagery classification using six different learning models. By jointly modeling spatial-temporal EEG dynamics, the hybrid CNN-LSTM architecture demonstrates clear superiority over both standalone deep learning models and traditional machine learning classifiers. In the experiment, we evaluate comprehensive quantitative metrics, detailed confusion matrices, feature-ranking analysis, reliability assessment through calibration, and model interpretability, providing a multi-perspective understanding of system performance, strengths, weaknesses, and class-wise error analysis. Note that, persistent misclassification of the Feet class and moderate overconfidence highlight ongoing challenges that must be addressed for real-world BCI reliability. At the end of the paper, we have deployed full API pipeline for the reproducibility and the comparisons of all six models. Finally, it has also been shown that all of the traditional ML and DL models are reproducible, exhibiting negligible difference between without and with API deployment. Future work can be focused on reducing deployment latency and improving scalability by integrating model optimization techniques such as quantization and edge-aware inference for real-time BCI applications. In addition, the framework can be extended to support cross-subject adaptation and continuous learning to enhance robustness and generalization across diverse EEG datasets.

% Balance the final reference page in the IEEE two-column layout.
\IEEEtriggeratref{13}

\end{document}